\documentclass[journal,twoside,web]{ieeecolor}
\usepackage{generic}
\usepackage{cite}
\usepackage{amsmath,amssymb,amsfonts}
\usepackage{algorithmic}
\usepackage{graphicx}
\usepackage{algorithm,algorithmic}
\usepackage{hyperref}
\hypersetup{hidelinks=true}
\usepackage{textcomp}
\usepackage{booktabs}
\usepackage{tabularx}
\usepackage{array}
\usepackage[most]{tcolorbox}
\usepackage[T1]{fontenc}
\usepackage{multirow}
\usepackage{tabularx}
\usepackage{booktabs}
\usepackage{array}
\usepackage{ragged2e}
\usepackage{makecell}
\usepackage{placeins}

\def\BibTeX{{\rm B\kern-.05em{\sc i\kern-.025em b}\kern-.08em
    T\kern-.1667em\lower.7ex\hbox{E}\kern-.125emX}}
\begin{document}
\title{A Complexity-Aware and Multidimensional Benchmark for Evaluating Large Language Models in Clinical Decision-Making and Hospital Operations}
\author{Jiahui Niu, Xin Ma and Lizhou Fan
\thanks{This work was supported in part by the National Natural Science Foundation of China (NSFC) under Grant 62573271, the Major Basic Research Project of the Shandong Provincial Natural Science Foundation under Grant ZR2025ZD24, and the Shandong Provincial Key Research and Development Program (Major Scientific and Technological Innovation Project) under Grant 2024CXGC010603, and in part by the Chinese University of Hong Kong Vice-Chancellor Early Career Professorship Scheme under Grant 441. (Corresponding authors: Xin Ma; Lizhou Fan.)}
\thanks{Jiahui Niu, Xin Ma is with the School of Control Science and Engineering, Shandong University, Ji’nan, Shandong, China }
\thanks{Lizhou Fan is with the	Department of Psychiatry, The Chinese University of Hong Kong, Shatin, Hong Kong SAR, China}
\thanks{The code is publicly available on Github: \url{https://github.com/PAI-CUHK/clinical-decision-complexity-benchmark}}
}

\maketitle

\begin{abstract}
Large language models (LLMs) are increasingly explored for clinical decision support and hospital operations, but their ability to solve medical problems with distinct computational structures remains unclear. We developed a complexity-aware benchmark encoding decision tasks through entities, attributes, rules, constraints, and outputs. It covers nine task families spanning polynomial-time (P), NP-complete feasibility, and NP-hard optimization, with 100 paired medical and symbolic instances per family across ten scales. We evaluated eight LLMs for answer correctness, solution feasibility, failure patterns, and optimization quality, using a distance-sensitive reference score ($S_d$) for NP-hard tasks. Our findings revealed substantial differences in model performance across computational complexity classes, with weighted accuracy highest on P tasks and lowest on NP-hard tasks. GPT-5.6 Sol achieved the highest weighted accuracy in all three classes. Scale effects also varied: accuracy declined with increasing scale in P tasks, showed no consistent trend in NP-complete tasks, and depended on task structure in NP-hard tasks. Correspondingly, token-limit errors were prominent in P and NP-complete tasks, whereas optimization errors dominated NP-hard tasks. Task-specific analyses linked these computational failures to clinical and operational decisions. Further analysis of NP-hard tasks showed that effective-answer counts and optimization quality were not consistently aligned. Paired comparisons further showed that the accuracy advantage of symbolic representation diminished across complexity classes, whereas medical framing was associated with higher optimization quality in diagnostic optimization. Together, these findings characterize the computational capabilities and limitations of LLMs in structured medical decision-making beyond answer accuracy alone.
\end{abstract}


\section{Introduction}
\label{sec:introduction}

\IEEEPARstart{L}{arge} language models (LLMs) are increasingly being explored for clinical decision-making and hospital operations, including triage, risk stratification, differential diagnosis, and resource scheduling \cite{singhal2023large,thirunavukarasu2023large,sandmann2024systematic,leibovitch2026prospective,wan2025surgery,wan2025enhancing}. These tasks differ not only in their clinical contexts but also in the underlying computational structures. For example, risk stratification may involve applying predefined scoring rules, whereas nurse rostering requires assigning staff under coverage, workload, and rest constraints, and operating room scheduling involves coordinating limited resources while optimizing scheduling objectives. This diversity makes computational complexity an important complementary dimension for systematically evaluating the capabilities and limitations of LLMs in clinical and hospital operational decision problems.

Medical LLM benchmarks have evaluated a broad range of clinically relevant capabilities. Medical question-answering studies have focused on response correctness and physician-assessed answer quality \cite{singhal2025toward}, while medical reasoning benchmarks have investigated multi-step inference and the application of domain knowledge \cite{lievin2024can,chen2025infusing}. Studies using medical image-based questions have further assessed diagnostic reliability and hallucination behavior \cite{hazra2025evaluating}. Collectively, these efforts have established important methods for evaluating the clinical knowledge, reasoning capabilities, and reliability of LLMs. However, the computational structures underlying clinical and hospital operational decision problems have received comparatively limited attention as an explicit dimension of evaluation. Consequently, how LLMs perform across clinical and hospital operational decision problems involving different computational requirements, from rule-based computation to constraint satisfaction and combinatorial optimization, remains insufficiently characterized.

In parallel, LLMs have been evaluated on computationally structured problems across algorithmic reasoning, combinatorial optimization, and scheduling.  Our previous benchmark, NPHardEval, organized algorithmic reasoning tasks into polynomial-time (P), NP-complete, and NP-hard classes and examined model performance across different instance scales \cite{fan2024nphardeval}. NLCO assesses the feasibility and optimization quality of model-generated solutions to natural-language combinatorial optimization problems \cite{jiang2026reasoning}, while SCHEDBench evaluates constraint satisfaction and solution quality in scheduling tasks, including nurse rostering \cite{sharma2026schedbench}. These benchmarks have advanced the evaluation of computational reasoning, constraint satisfaction, and optimization. However, how these capabilities manifest across heterogeneous clinical and hospital operational decision problems remains insufficiently characterized, particularly regarding the task-specific manifestations of computational errors in medical decisions. Moreover, for NP-hard tasks, objective gaps calculated against a single reference value may not fully capture the relative quality of feasible solutions. It also remains unclear how medical semantics affect LLM performance when the underlying computational structure, constraints, and objectives are held constant. 

\begin{figure*}[!t]
\centerline{\includegraphics[width=\linewidth]{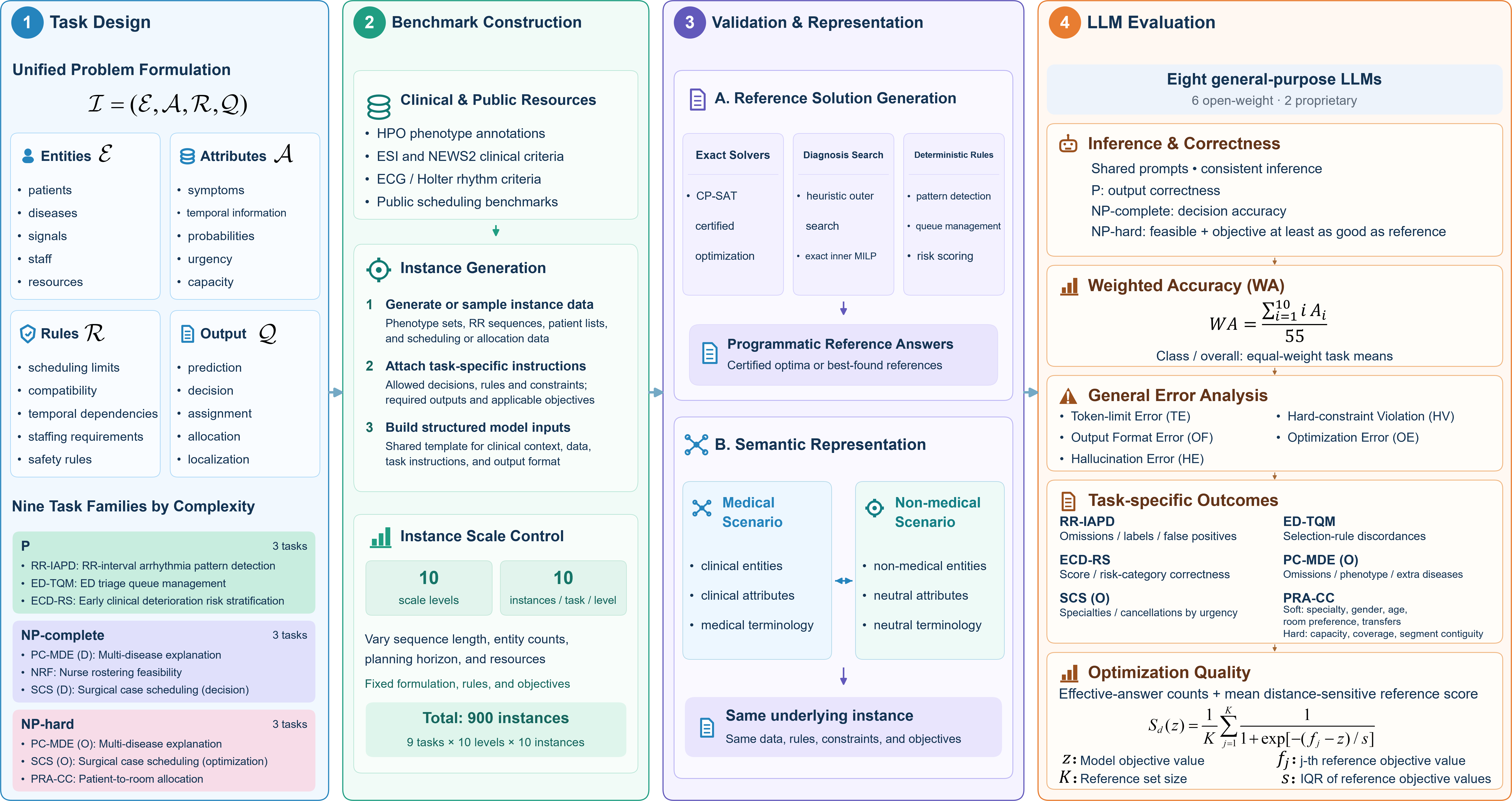}}
\caption{Overview of the proposed complexity-aware framework for evaluating LLMs on clinically and hospital operational decision problems.}
\label{fig:framework}
\end{figure*}

To address these gaps, we develop a unified complexity-aware framework for systematically evaluating LLMs on clinical and hospital operational decision problems. As illustrated in Fig.~\ref{fig:framework}, the framework comprises four interconnected components: task design, benchmark construction, benchmark validation and paired representation, and LLM evaluation. The resulting benchmark covers nine task families spanning polynomial-time (P), NP-complete feasibility, and NP-hard optimization problems, extending complexity- and scale-based evaluation to clinically grounded decisions. It further incorporates paired medical and symbolic representations, reference-based optimization assessment, multidimensional performance evaluation, and task-specific error analysis. Together, these components enable systematic characterization of LLM capabilities across different computational structures and examination of how clinical context influences computational decision-making. The main contributions of this work are as follows:

\begin{itemize}
    \item	We develop a complexity-aware framework that formalizes clinical and hospital operational decision tasks as structured computational problems spanning polynomial-time (P), NP-complete feasibility, and NP-hard optimization.

    \item We construct a synthetic but clinically grounded benchmark comprising nine task families and 900 instances across ten controlled scale levels, with reference solutions generated and validated using task-specific algorithms and solver-based procedures.

    \item We create paired clinical and symbolic representations of identical computational instances to isolate the influence of medical semantics across complexity classes and instance scales.

    \item We establish a multidimensional evaluation protocol that combines task-appropriate measures of correctness and feasibility with a five-category taxonomy of general failure modes and task-specific errors analysis.

    \item We introduce a distance-sensitive reference score ($S_d$) that evaluates feasible NP-hard solutions against instance-specific sets of high-quality reference solutions, capturing both relative solution quality and objective-value differences.
\end{itemize}

\section{Materials and Methods}

\subsection{Computational Task Design}

To systematically evaluate the computational problem-solving capabilities of LLMs, we formalized each task instance using four core components: entities, attributes, task rules, and required outputs. Each instance is represented as
\[
\mathcal{I}=(\mathcal{E},\mathcal{A},\mathcal{R},\mathcal{Q}),
\]
where $\mathcal{E}$ denotes the entities involved in each task, such as patients, diseases, physiological signal sequences, nurses, and operating rooms. $\mathcal{A}$ represents their associated attributes, including time-stamped physiological measurements, disease--phenotype associations, urgency levels, demographic characteristics, and resource capacities. $\mathcal{R}$ specifies the task-specific rules and constraints. For P tasks, these define pattern detection, triage prioritization, and clinical risk scoring; for NP-complete tasks, they specify the conditions for solution feasibility; and for NP-hard tasks, they comprise hard constraints and soft constraints that contribute to the optimization objective. Finally, $\mathcal{Q}$ defines the required outputs, such as detected patterns, patient processing orders, feasibility decisions, and resource allocation schedules. For NP-hard tasks, it also specifies the objective to be optimized. This representation provides a common formal basis for heterogeneous clinical and hospital operational decision problems while preserving their domain-specific requirements.

The benchmark comprises nine task families spanning polynomial-time (P), NP-complete feasibility, and NP-hard optimization problems. Task selection followed four criteria: coverage of all three computational categories, diversity of underlying computational structures, clinical or operational relevance, and support for controlled scaling and programmatic verification of reference outputs and objective values. Accordingly, the selected tasks  represent distinct clinical and healthcare operational decision problems rather than minor variations of a single computational formulation.

Table~\ref{tab:task_design} summarizes the nine task families, including their entities $\mathcal{E}$, attributes $\mathcal{A}$, task rules $\mathcal{R}$, required outputs $\mathcal{Q}$, together with their corresponding computational formulations and complexity classes. These specifications provide the basis for benchmark instance generation, reference-solution construction, and model evaluation.

\begin{table*}[t]
\centering
\caption{Computational characterization of the nine clinical and hospital operational decision tasks. }
\label{tab:task_design}
\scriptsize
\renewcommand{\arraystretch}{1.2}
\setlength{\tabcolsep}{2.5pt}

\begin{tabularx}{\textwidth}{
    >{\centering\arraybackslash}p{0.4cm}
    >{\RaggedRight\arraybackslash}p{2.65cm}
    >{\centering\arraybackslash}p{1.35cm}
    >{\hsize=0.75\hsize\RaggedRight\arraybackslash}X
    >{\hsize=1.05\hsize\RaggedRight\arraybackslash}X
    >{\hsize=1.25\hsize\RaggedRight\arraybackslash}X
    >{\hsize=0.95\hsize\RaggedRight\arraybackslash}X
}
\toprule
\textbf{Task} &
\makecell[l]{\textbf{Task}} &
\textbf{Complexity} &
\makecell[l]{$\boldsymbol{\mathcal{E}}$:\textbf{Entities}} &
\makecell[l]{$\boldsymbol{\mathcal{A}}$:\textbf{Attributes}} &
\makecell[l]{$\boldsymbol{\mathcal{R}}$:\textbf{Rules}} &
\makecell[l]{$\boldsymbol{\mathcal{Q}}$:\textbf{Required output}} \\
\midrule

1 &
\makecell[l]{\textbf{RR-IAPD}\\
RR-interval arrhythmia\\
pattern detection} &
P &
RR sequences &
RR durations; sequence order &
Predefined pattern criteria &
Detected patterns and starting positions \\

2 &
\makecell[l]{\textbf{ED-TQM}\\
Emergency department \\
triage queue management} &
P &
Patients; physician &
Arrival times; ESI; service durations; age; NRS &
Cascading ESI escalation; priority tie-breaking; non-preemptive service &
Patient processing order \\

3 &
\makecell[l]{\textbf{ECD-RS}\\
Early deterioration\\
risk stratification} &
P &
Patients &
Timestamped NEWS2 components &
NEWS2 scoring; component-wise maxima; risk and urgent-review thresholds &
Total scores; risk categories; urgent-review status \\

4 &
\makecell[l]{\textbf{PC-MDE (D)}\\
Phenotype clustering and \\
multi-disease explanation \\
decision} &
\makecell[c]{NP-\\complete} &
Diseases; phenotypes &
Disease--phenotype probabilities; phenotype similarities; threshold &
Phenotype clustering; disease assignment; composite-score threshold &
Binary feasibility decision \\

5 &
\makecell[l]{\textbf{NRF}\\
Nurse rostering\\
feasibility} &
\makecell[c]{NP-\\complete} &
Nurses; shifts; days &
Qualifications; contracts; staffing demands &
Staffing coverage; soft rostering penalties; penalty threshold &
Binary feasibility decision \\

6 &
\makecell[l]{\textbf{SCS (D)}\\
Surgical case \\ 
scheduling decision} &
\makecell[c]{NP-\\complete} &
Surgeries; OR-days &
Durations; urgency; specialties; OR capacities &
Assignment and capacity constraints; turnover; scheduling penalties; threshold &
Binary feasibility decision \\

7 &
\makecell[l]{\textbf{PC-MDE (O)}\\
Phenotype clustering and \\
multi-disease explanation \\
optimization} &
\makecell[c]{NP-\\hard} &
Diseases; phenotypes &
Disease--phenotype probabilities; phenotype similarities &
Same scoring components as PC-MDE (D); maximize total score &
Optimal phenotype partition and disease assignments \\

8 &
\makecell[l]{\textbf{SCS (O)}\\
Surgical case \\
scheduling optimization} &
\makecell[c]{NP-\\hard} &
Surgeries; OR-days &
Durations; urgency; specialties; OR capacities &
Same assignment and capacity constraints as SCS (D); minimize total penalty &
Minimum-penalty OR schedule \\

9 &
\makecell[l]{\textbf{PRA-CC}\\
Patient-to-room allocation \\
under clinical constraints} &
\makecell[c]{NP-\\hard} &
Patients; rooms &
Demographics; stay intervals; room properties; specialty needs &
Continuous stay coverage; capacity; allocation penalties &
Longitudinal room assignments \\

\bottomrule
\end{tabularx}
\end{table*}

\subsection{Benchmark Construction}

We constructed 900 instances across nine clinical and hospital operational decision task families, with ten instances at each of ten scale levels. Benchmark construction was informed by public biomedical resources, established scheduling benchmarks, clinical guidelines, and task-specific criteria reported in the literature.

The two phenotype-based diagnostic tasks, Phenotype Clustering and Multi-Disease Explanation (PC-MDE (D)) and its optimization variant (PC-MDE (O)), were constructed using rare-disease annotations from the Human Phenotype Ontology (HPO) release of February 16, 2026 \cite{kohler2021human}. Both tasks model phenotype-based differential diagnosis by evaluating candidate diseases against patients' observed phenotypes and disease-associated phenotype profiles \cite{kohler2009clinical}. Relationships among phenotype terms were quantified using semantic similarity measures \cite{kohler2009clinical}, while disease-specific phenotype likelihoods were incorporated to represent the strength of phenotype--disease associations \cite{robinson2020interpretable,yang2023robust}. Associations with fewer than 10 observations or probabilities outside $[0.05,0.95]$ were excluded, with duplicate pairs resolved by retaining the highest probability. The 15 highest-probability phenotypes were selected per disease; diseases with fewer than five selected phenotypes were excluded, followed by removal of onset-related and contextual modifiers and exclusion of diseases with fewer than three remaining phenotypes. Retained probabilities defined phenotype likelihoods, and pairwise similarities were calculated using Lin's information-content measure over the HPO hierarchy \cite{lin1998information}. The resulting disease-specific profiles, likelihoods, and similarities were used to generate PC-MDE instances.

The remaining task families were derived from established benchmarks, published clinical criteria, and relevant literature. Patient-to-Room Allocation under Clinical Constraints (PRA-CC) was adapted from the KU Leuven Patient Admission Scheduling benchmark \cite{demeester2010hybrid}. The decision and optimization variants of Surgical Case Scheduling (SCS (D) and SCS (O)) were based on the University of Twente operating-room scheduling benchmark \cite{leeftink2018case}, whereas Nurse Rostering Feasibility (NRF) was informed by the First International Nurse Rostering Competition \cite{burke2014new}. RR-interval Arrhythmia Pattern Detection (RR-IAPD) incorporated RR-interval analysis criteria reported in ECG and Holter studies \cite{contijoch2016quantification,nilsson1987distribution,hingorani2016arrhythmias,bus2023new}. Emergency Department Triage Queue Management (ED-TQM) used the Emergency Severity Index (ESI) framework to define initial triage acuity levels \cite{gilboy2012emergency}. Early Clinical Deterioration Risk Stratification (ECD-RS) followed the National Early Warning Score 2 (NEWS2) scoring system \cite{rcp2017news2}. Based on these sources and the corresponding task specifications, we generated or sampled RR sequences, patient profiles, staffing requirements, surgical cases, and room allocation data. 

Each instance was converted into a structured model input using a common prompt template with seven sections: clinical context, instance data, decision space, definitions and rules, validity constraints, task objective, and required output format. The clinical context specified the relevant domain background, assumptions, and scope limitations, while the instance data described the entities and their attributes ($\mathcal{E}$ and $\mathcal{A}$). The decision space defined the allowable decisions or candidate outputs. The definitions and rules, and validity constraints sections jointly specified the task-specific rules and constraints ($\mathcal{R}$). Finally, the task objective and required output format defined the expected result, optimization objective where applicable, and response schema ($\mathcal{Q}$). The common template and task-specific prompt specifications are provided in Appendix~\ref{app:prompt}.

Ten scale levels were generated by varying task-specific input dimensions, including sequence length, entity and resource counts, and planning-horizon length. Attribute values were sampled or generated from predefined task-specific distributions, while entity types, attribute definitions, rules, constraints, and required outputs or objectives remained fixed. Specifically, RR-IAPD sequences ranged from 28 to 64 RR intervals, increasing by four per level; ED-TQM included 20--38 patients, increasing by two per level; and ECD-RS included 13--40 patients, increasing by three per level, with three observations per patient. PC-MDE (D) and PC-MDE (O) contained 20--29 observed phenotypes and 15--24 candidate diseases, with both dimensions increasing by one per level. NRF ranged from 6 to 33 nurses and 14 to 77 planning days, increasing by three nurses and seven days per level. SCS (D) and SCS (O) included 20--47 surgical cases, increasing by three per level, with planning horizons of 4--10 OR-days. PRA-CC included 11--20 patients and corresponding planning horizons of 11--20 days, with both dimensions increasing by one per level.

\subsection{Benchmark Validation and Paired Representation}

Task-specific reference results were established to evaluate model outputs. In addition, each medical instance was paired with a corresponding symbolic, non-medical representation of the same underlying computational problem. The paired instances retained identical data, rules, constraints, objectives, and reference results, enabling controlled evaluation of the influence of medical semantics on LLM performance. 

Reference results were established using task-specific deterministic rules, constraint programming, or heuristic search combined with exact optimization. For RR-IAPD, ED-TQM, and ECD-RS, reference outputs were generated by implementing the corresponding pattern-detection, queue-management, and clinical risk-scoring rules.NRF, SCS (D), SCS (O), and PRA-CC were solved using the CP-SAT solver in Google OR-Tools (version 9.11.4210), with a time limit of 60 s per instance. 

For PC-MDE (D) and PC-MDE (O), we employed a two-stage procedure. A heuristic outer-level search with multiple restarts and perturbations explored candidate phenotype partitions, followed by an exact mixed-integer linear programming (MILP) procedure to optimize disease assignments for each candidate partition. The overall search was limited to 60 seconds per instance, and the highest-scoring solution identified within this limit was retained as the reference. For the three balanced NP-complete tasks, PC-MDE (D), NRF, and SCS (D), YES and NO instances were generated with equal probabilities (0.5) by setting the decision threshold relative to the score or penalty of the corresponding instance-specific reference solution.

Each medical instance was paired with a symbolic, non-medical counterpart through semantic mapping rather than independent generation. Medical entities, attribute labels, terminology, and contextual descriptions were replaced with corresponding non-medical concepts, while the underlying data, entity relationships, rules, constraints, objectives, and output requirements were preserved. Thus, each pair represented the same computational problem under two different semantic framings.

Consistency between the paired representations was verified using automated constraint checks and recalculation of task-specific scores or objective values. Reference outputs were also mapped to the corresponding non-medical entities and labels, ensuring aligned evaluation targets across both representations. The task-specific semantic mappings are detailed in Appendix~\ref{app:semantic_mapping}.

\subsection{Evaluated LLMs and Inference Settings}

We evaluated eight general-purpose LLMs, including six open-weight models and two proprietary models.

\textbf{Open-weight models:} The evaluated models comprised three Qwen models: Qwen3.5 397B A17B (397B parameters) \cite{qwen35_397b_a17b}, Qwen3.6 35B A3B (35B parameters) \cite{qwen36_35b_a3b}, and Qwen3.8 27B (27B parameters) \cite{qwen38_27b}; DeepSeek V4 Flash 0731, a mixture-of-experts model with 285B total and 13B active parameters \cite{deepseek_v4_report}; Mistral Small 4 119B 2603, a hybrid model with 119B total and 6.5B active parameters \cite{mistral_small_4}; and OpenAI's gpt-oss-120b, with 117B total and 5.1B active parameters \cite{openai_gpt_oss_120b}.

\textbf{Proprietary models:} We also evaluated GPT-5.6 Sol \cite{openai_gpt56_sol} and Claude Sonnet 5 \cite{anthropic_claude_sonnet5}.

For inference, the maximum output token budget was set to 65,536 for open-weight models and 16,384 for proprietary models. All other inference parameters followed the default settings of the respective inference interfaces.

\subsection{Evaluation Protocol}

The evaluation protocol comprised four components: task-dependent correctness assessment, general failure classification, task-specific outcome analysis, and optimization-quality assessment for NP-hard tasks. Model outputs were evaluated against task-specific reference results using criteria aligned with the requirements of each computational complexity class.

For polynomial-time (P) tasks, correctness was determined using task-specific exact-match criteria. For NP-complete decision tasks, the predicted binary label (YES or NO) label was compared directly with the corresponding reference label. For NP-hard optimization tasks, each model-generated solution was first checked against all hard constraints. A solution violating one or more hard constraints was classified as infeasible and therefore incorrect.  For each feasible solution, its objective value was then recalculated using the task-specific objective function. A feasible solution was considered correct only when its objective value matched or improved upon the reference value, according to whether the task required minimization or maximization. To aggregate accuracy across the ten instance-scale levels while placing greater emphasis on larger instances, we defined weighted accuracy (WA) as follows:
\begin{equation}
\mathrm{WA}
=
\frac{\sum_{i=1}^{10} i A_i}{55},
\end{equation}
where $A_i$ denotes the accuracy at scale level $i$ is the corresponding scale-level weight. Thus, higher scale levels contribute more strongly to the task-level score. Class-level WA was computed as the unweighted arithmetic mean of task-level WA scores within each complexity class, and overall WA was calculated as the unweighted arithmetic mean across all nine task families.

To characterize failure modes beyond overall correctness, we classified incorrect responses into five predefined categories. Token-limit Error (TE) denotes responses that were missing, truncated, or incomplete because of output-length limitations. Output Format Error (OF) refers to responses that could not be parsed or failed to follow the required output schema. Hallucination Error (HE) indicates the introduction of entities, values, or assignments not supported by the input instance. These three categories were applied  across all nine task families. 

For NP-hard optimization tasks, two additional categories were used. Hard-constraint Violation (HV) denotes a generated solution that violated at least one mandatory constraint. Optimization Error (OE) refers to a feasible solution whose objective value was worse than the reference value under the corresponding minimization or maximization direction. Invalid responses did not meet the definition of any predefined category were grouped as other invalid answers.

The general error taxonomy captures broad failure mechanisms but does not reflect the clinical or operational significance of task-specific discrepancies. We therefore conducted an additional task-level outcome analysis using criteria tailored to each P and NP-hard task. 

For RR-IAPD, reference-positive RR positions were classified as correctly matched, missed, or assigned an incorrect pattern label;, additional detections and unassessable outputs were recorded separately.For ED-TQM, patient selections were categorized as rule matches, triage-priority errors, vulnerability-priority errors, pain-priority errors, or arrival-order errors,. For ECD-RS, outcomes were classified as fully correct when both the NEWS2 score and risk category matched the reference, or as score mismatches, risk overestimation, risk underestimation, or unassessable cases. 

For PC-MDE (O), we recorded matched and missed reference-positive diseases, incorrect phenotype assignments, additional disease predictions, and unassessable outputs recorded separately. For SCS (O) we counted specialty matches and mismatches and categorized cancelled procedures by urgency level as emergency, urgent, or elective. For PRA-CC, hard-constraint violations were classified as capacity exceedances, stay-coverage gaps, or non-contiguous assignment segments. Soft-constraint events included specialty, gender, and age mismatches, room-preference violations, and room transfers. Unassessable outputs were recorded separately for all applicable tasks.

For NP-hard tasks, feasible-solution availability and optimization quality were evaluated separately. An effective answer was defined as a  model-generated solution that satisfied all hard constraints and had a computable objective value. The number of effective answers measured the model’s ability to generate feasible solutions, whereas the mean distance-sensitive reference scores ($S_d$) evaluated the optimization quality of those solutions.

For each NP-hard instance, the feasible reference solution obtained during benchmark validation was used to  guide a task-specific mixture-sampling procedure. The sampler generated 16,384 feasible candidate solutions, of which the 3,277 solutions with the best objective values (the top 20\%) were retained as the instance-specific reference set. For SCS (O), the sampler combined reference-guided and objective-increment-guided strategies, PRA-CC used reference-guided sampling, whereas PC-MDE (O) combined reference-guided, phenotype-association-guided, and uniform sampling. Detailed sampling procedures and parameter settings are provided in Appendix~\ref{app:reference_sampling}.

For a feasible model-generated solution with minimization objective value $z$, let $f_1,\ldots,f_K$ denote the objective values of the solutions in the corresponding reference set. We defined the distance-sensitive reference score as follow:
\begin{equation}
S_d(z)
=
\frac{1}{K}
\sum_{j=1}^{K}
\frac{1}{1+\exp\left[-\frac{f_j-z}{s}\right]},
\end{equation}
where $K=3,277$ and $s$ is a scale parameter defined as the interquartile range (IQR) of the reference objective values:
\begin{equation}
s=P_{75}(f)-P_{25}(f).
\end{equation}
when the IQR was zero but the reference values had a nonzero range, the range was used as the scaling parameter. The score ranges between 0 and 1, with higher values indicating better optimization performance relative to the reference set. By incorporating the magnitude and direction of objective differences through a sigmoid transformation, $S_d$ provides a distance-sensitive comparison against multiple high-quality feasible reference solutions rather than relying on an objective gap based on a single reference value.

For each model and task, the mean distance-sensitive reference score was calculated over all effective answers for which $S_d$ was defined:
\begin{equation}
\overline{S_d}
=
\frac{1}{N_{S_d}}
\sum_{i\in\mathcal{J}_{S_d}}
S_d(z_i),
\end{equation}
where $\mathcal{J}_{S_d}$ denotes the set of effective answers with defined reference scores, $z_i$ is the objective value of the model-generated solution for instance $i$, and $N_{S_d}=|\mathcal{J}_{S_d}|$. Effective-answer counts were reported separately from mean $S_d$ to distinguish the model’s ability to generate feasible solutions from the optimization quality of those solutions.

\section{Results}

\subsection{Performance Across Computational Complexity Classes and Instance Scales}

We compared model performance across polynomial-time (P), NP-complete, and NP-hard tasks using weighted accuracy (WA). To assess the effect of problem scale, we further examined task-level accuracy across ten controlled instance-scale levels (L1–L10) for each of the nine task families.

\begin{figure}[!t]
\centerline{\includegraphics[width=\linewidth]{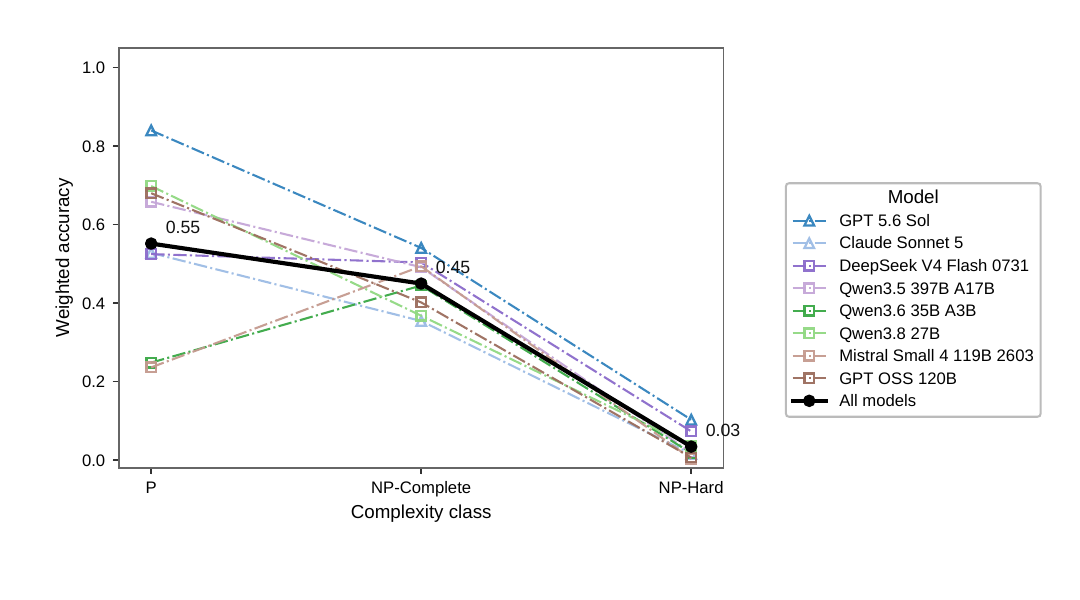}}
\caption{Weighted accuracy of the evaluated LLMs across computational complexity classes.}
\label{fig:complexity_performance}
\end{figure}

\begin{table}[t]
\centering
\caption{Weighted Accuracy of the Evaluated LLMS Across Computational Complexity Classes}
\label{tab:complexity_performance}
\renewcommand{\arraystretch}{1.15}
\setlength{\tabcolsep}{7pt}
\begin{tabular}{lccc}
\hline
Model & P & NP-Complete & NP-Hard \\
\hline
GPT-5.6 Sol & \textbf{0.840} & \textbf{0.541} & \textbf{0.103} \\
Claude Sonnet 5 & 0.528 & 0.355 & 0.016 \\
DeepSeek V4 Flash 0731 & 0.525 & 0.504 & 0.073 \\
Qwen3.5 397B A17B & 0.658 & 0.492 & 0.019 \\
Qwen3.6 35B A3B & 0.248 & 0.445 & 0.018 \\
Qwen3.8 27B & 0.698 & 0.368 & 0.036 \\
Mistral Small 4 119B 2603 & 0.236 & 0.494 & 0.004 \\
GPT OSS 120B & 0.680 & 0.402 & 0.007 \\
\hline
\end{tabular}
\end{table}

Fig.~\ref{fig:complexity_performance} presents the weighted accuracy (WA) of the eight LLMs across three computational complexity classes, with detailed results in Table~\ref{tab:complexity_performance}. Mean WA decreased from 0.55 for P tasks to 0.45 for NP-complete and 0.03 for NP-hard tasks. GPT-5.6 Sol achieved the highest WA in all three classes (0.840, 0.541, and 0.103, respectively). Among the remaining models, Qwen3.8 27B, GPT OSS 120B, and Qwen3.5 397B A17B performed relatively well on P tasks, with WA values of 0.698, 0.680, and 0.658, respectively. On balanced NP-complete tasks, only GPT-5.6 Sol (0.541) and DeepSeek V4 Flash 0731 (0.504) exceeded the 0.50 chance baseline, while the other models achieved WA values between 0.355 and 0.494.

Performance was substantially lower on NP-hard tasks, with WA ranging from 0.004 to 0.103. Following GPT-5.6 Sol, DeepSeek V4 Flash 0731 achieved 0.073 and Qwen3.8 27B achieved 0.036, while the remaining models scored no higher than 0.019. These results highlight the substantial differences in LLM performance across computational complexity classes, particularly the difficulty of NP-hard optimization.

\begin{figure*}[!t]
\centerline{\includegraphics[width=\linewidth]{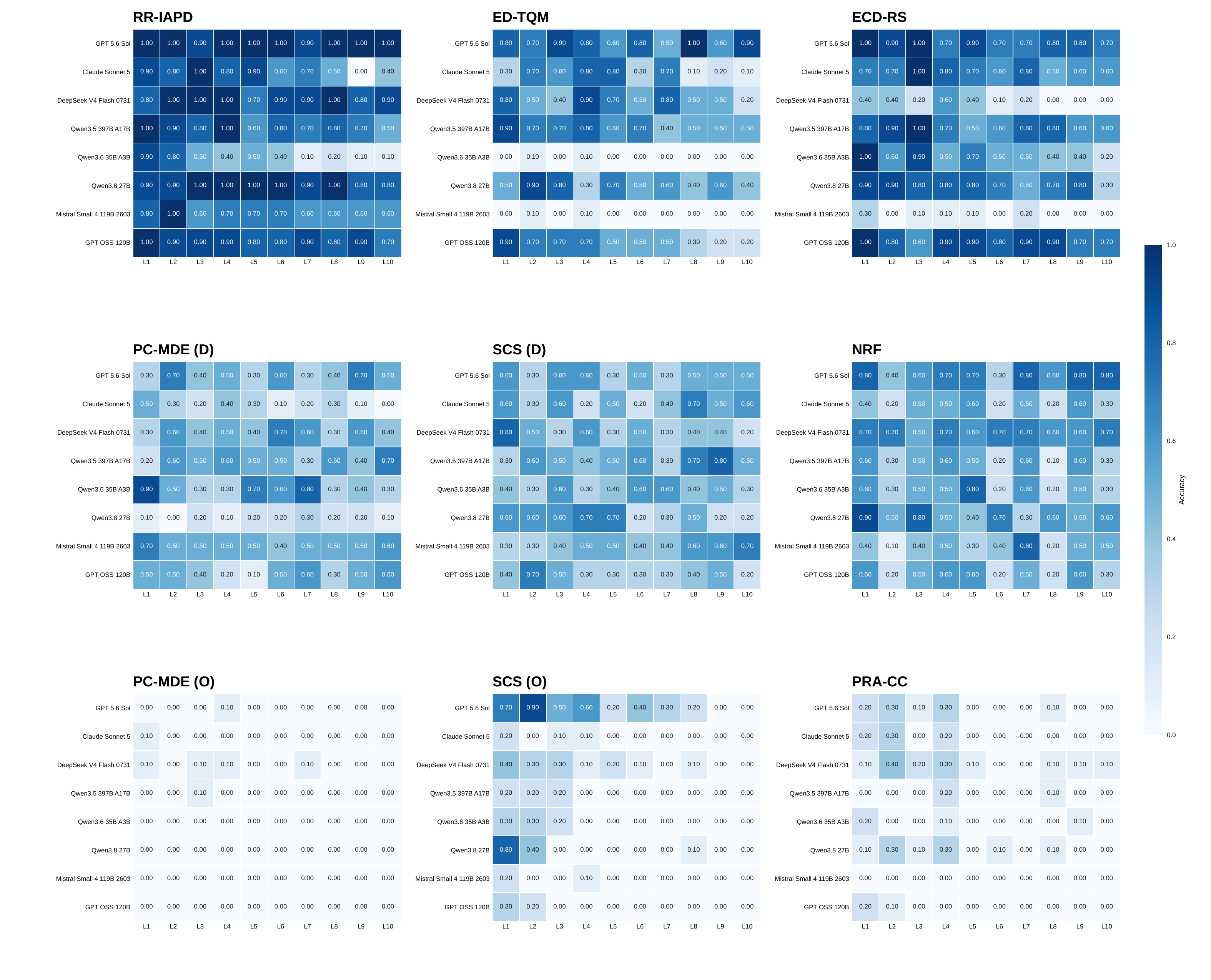 }}
\caption{Task-level accuracy of eight LLMs across nine clinically grounded computational tasks and ten instance-scale levels (L1–L10).}
\label{fig:task_scale_performance}
\end{figure*}

Fig.~\ref{fig:task_scale_performance} shows task-level accuracy across ten instance-scale levels (L1--L10) for the nine task families.

For P tasks, accuracy generally declined with increasing instance scale, although the extent of degradation varied across tasks and models. In RR-IAPD, Qwen3.6 35B A3B declined from 0.90 at L1 to 0.10 at L10, whereas GPT-5.6 Sol maintained accuracy of 0.90--1.00 throughout. Similar contrasts were observed in ED-TQM, where GPT OSS 120B declined from 0.90 to 0.20, and in ECD-RS, where DeepSeek V4 Flash 0731 declined from 0.40 at L1 to zero at L8--L10. 

For the three balanced NP-complete tasks, accuracy generally fluctuated around the 0.50 chance baseline, without a consistent scale-related trend. Nevertheless, substantial differences remained across models and tasks. For example, Qwen3.6 35B A3B achieved 0.90 at L1 in PC-MDE (D), whereas Qwen3.8 27B remained at or below 0.30 across all levels. In NRF, DeepSeek V4 Flash 0731 maintained relatively stable accuracy of 0.60--0.70 throughout, indicating that model-specific performance differences persisted across instance scales.

Among NP-hard tasks, the effects of scale differed markedly across task families. PC-MDE (O) and PRA-CC remained difficult even at the smallest scales, with accuracy predominantly near zero. In contrast, SCS (O) exhibited pronounced scale-related deterioration: GPT-5.6 Sol declined from 0.90 at L2 to zero at L9--L10, while Qwen3.8 27B declined from 0.80 at L1 to zero at L3. All eight models obtained zero accuracy at L9 and L10. Thus, the scale-related decline was particularly evident in SCS (O), whereas PC-MDE (O) and PRA-CC presented substantial difficulties even at smaller scales.

\subsection{General Failure Modes and Task-Specific Error Profiles}

\begin{figure}[!t]
\centerline{\includegraphics[width=\linewidth]{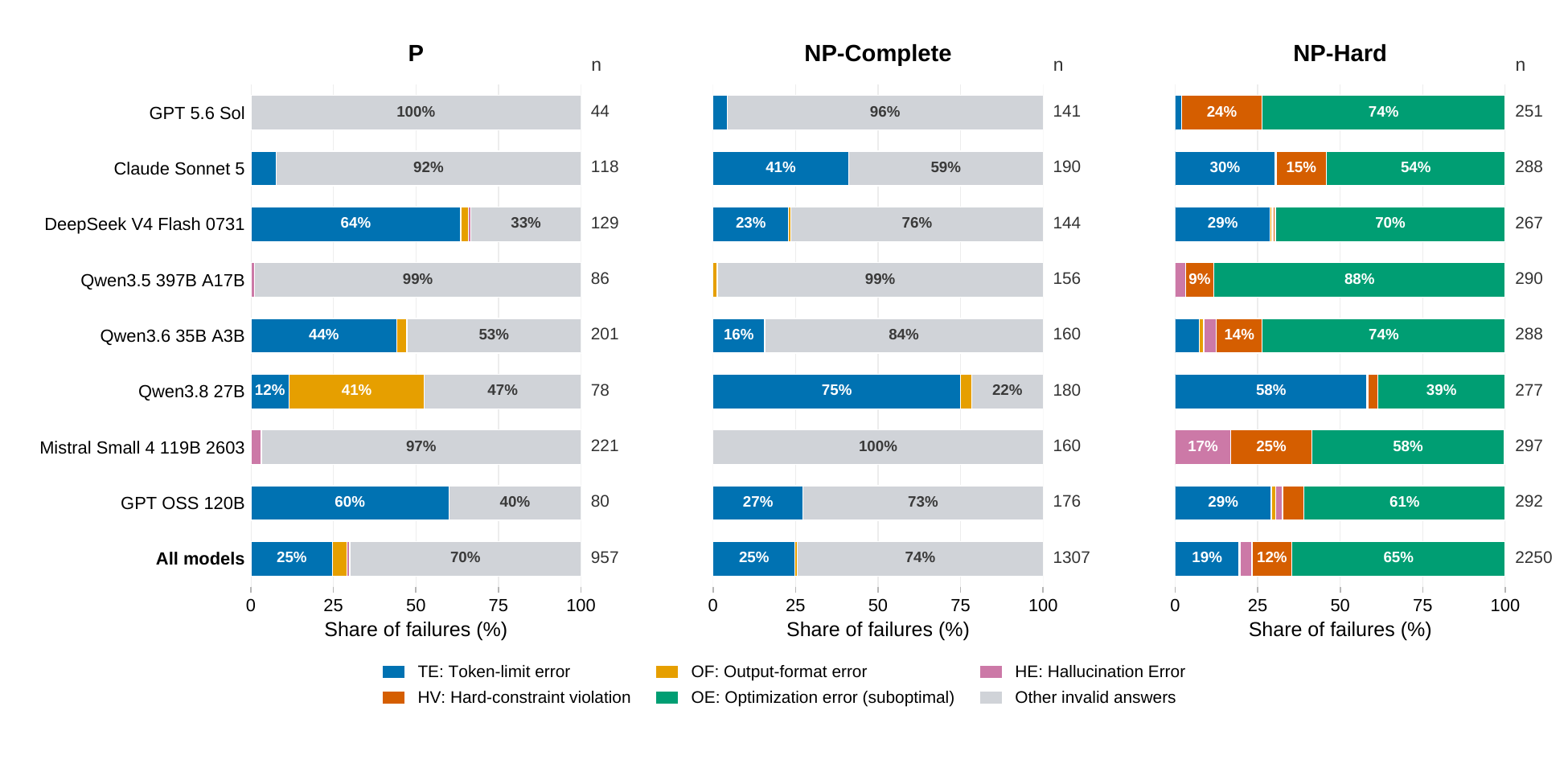}}
\caption{Distribution of LLM failure categories across the three computational complexity classes.}
\label{fig:failure_distribution}
\end{figure}

\begin{figure*}[!t]
\centerline{\includegraphics[width=\linewidth]{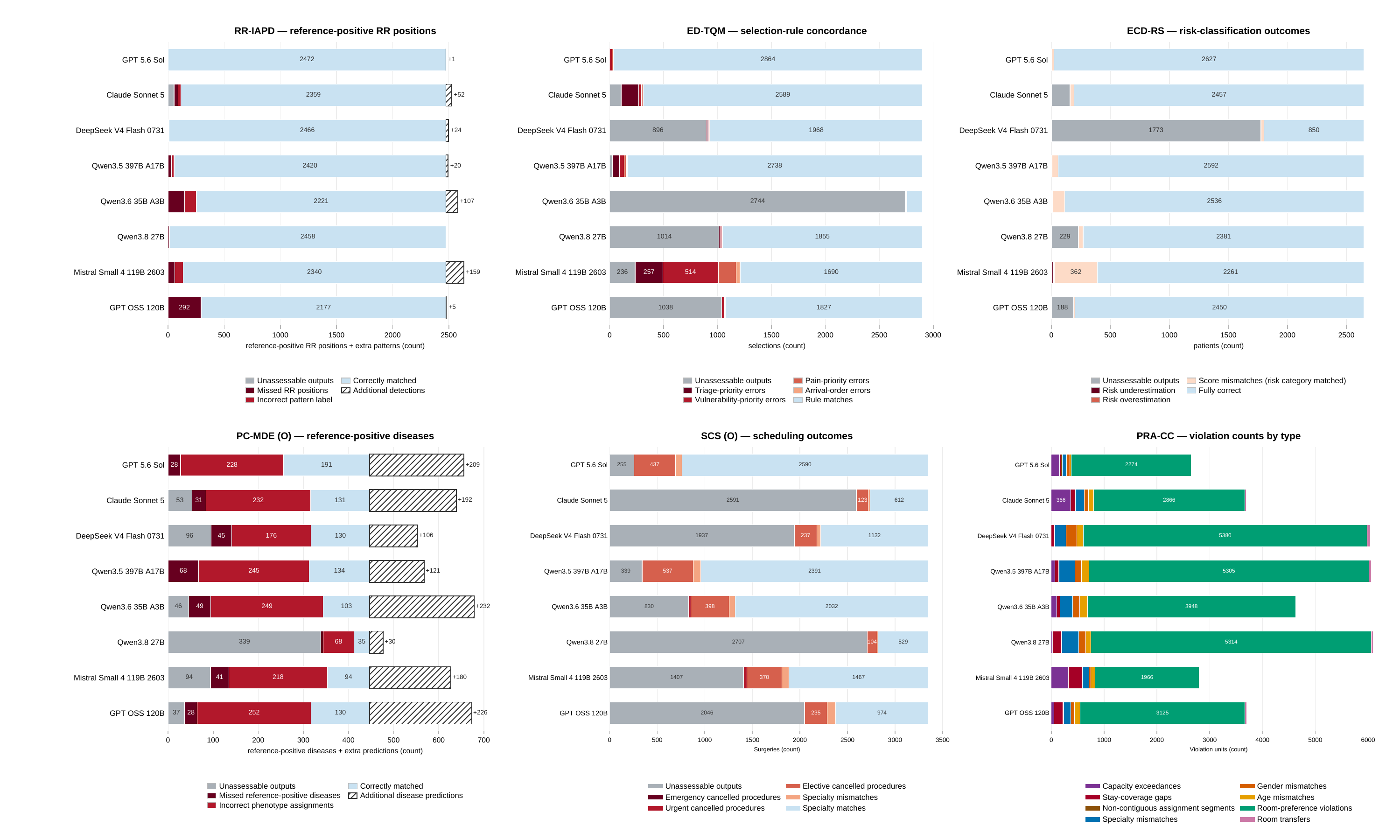}}
\caption{Task-specific outcome profiles of the evaluated LLMs across six clinical computational tasks: RR-IAPD, ED-TQM, ECD-RS, PC-MDE (O), SCS (O), and PRA-CC. }
\label{fig:medical_metrics}
\end{figure*}

Accuracy measures the frequency of correct outputs but does not reveal the underlying causes of failure. We therefore examined general failure modes across the three computational complexity classes (Fig.~\ref{fig:failure_distribution}) and task-specific outcomes for the six P and NP-hard tasks (Fig.~\ref{fig:medical_metrics}). NP-complete tasks were excluded from task-specific profiling because their binary YES/NO outputs did not support more detailed outcome analysis. Error-category proportions were calculated using failed instances as the denominator.

For P tasks, Token-limit errors (TE) constituted 25\% of failures across the eight models. DeepSeek V4 Flash 0731 and GPT OSS 120B had particularly high TE proportions, at 64\% and 60\% of their respective failures. Output format errors (OF) represented 41\% of Qwen3.8 27B's failures, while hallucination errors (HE) were also observed among the failures of Mistral Small 4 119B 2603.

TE also constituted 25\% of NP-complete failures across the eight models. At the model level, TE represented less than 5\% of GPT-5.6 Sol's failures but 75\% of Qwen3.8 27B's. The corresponding proportions were 41\% for Claude Sonnet 5 and 27\% for GPT OSS 120B. OF and HE were relatively uncommon across the evaluated models.

NP-hard tasks showed a different error distribution. Optimization errors (OE) were the dominant failure category, accounting for 65\% of failures, followed by TE (19\%) and hard-constraint violations (HV, 12\%). At the model level, OE constituted 89\% of Qwen3.5 397B A17B's failures and 74\% of failures for both GPT-5.6 Sol and Qwen3.6 35B A3B. Qwen3.8 27B showed a contrasting pattern, with TE (57\%) exceeding OE (40\%). HV also represented substantial proportions of failures for Mistral Small 4 119B 2603 (25\%) and GPT-5.6 Sol (24\%).
Thus, NP-hard failures were primarily optimization-related, although output incompleteness and constraint violations remained important for specific models.

Fig.~\ref{fig:medical_metrics} presents task-specific outcome distributions across the six P and NP-hard tasks. In RR-IAPD, errors mainly involved missed and additional pattern detections. Mistral Small 4 119B 2603 and Qwen3.6 35B A3B produced 159 and 107 additional detections, respectively, whereas GPT OSS 120B missed 292 reference-positive positions but generated only five additional detections. In ED-TQM, Mistral Small 4 119B 2603 produced 514 vulnerability-priority and 257 triage-priority errors. In ECD-RS, scoring errors were prominent, with Mistral Small 4 119B 2603 producing 362 score mismatches; Qwen3.6 35B A3B also exhibited frequent scoring errors.

In PC-MDE (O), errors primarily involved incorrect phenotype assignments and additional disease predictions. Qwen3.6 35B A3B produced 249 incorrect assignments and 232 additional predictions, compared with 228 and 209, respectively, for GPT-5.6 Sol. In SCS (O), errors mainly involved elective-case cancellations and specialty mismatches. Qwen3.5 397B A17B scheduled 2,674 specialty-matched procedures but cancelled 587 elective cases, compared with 2,590 matched procedures and 437 cancellations for GPT-5.6 Sol. Mistral Small 4 119B 2603 produced 109 specialty mismatches and 552 elective cancellations.  

In PRA-CC, room-preference violations were frequent, particularly for DeepSeek V4 Flash 0731 (5,380), Qwen3.8 27B (5,314), and Qwen3.5 397B A17B (5,305), compared with 2,274 for GPT-5.6 Sol and 1,966 for Mistral Small 4 119B 2603. Capacity exceedances were also prominent for Claude Sonnet 5 and Mistral Small 4 119B 2603. These task-specific profiles reveal distinct clinical and operational error patterns beyond those captured by aggregate accuracy.

\subsection{Feasibility Solution Availability and Optimization Quality on NP-Hard Tasks}

\begin{table*}[t]
\centering
\caption{Effective answer counts and mean distance-sensitive reference scores across NP-hard optimization tasks}
\label{tab:optimization_quality}
\renewcommand{\arraystretch}{1.2}
\setlength{\tabcolsep}{3pt}
\scriptsize
\begin{tabular*}{\textwidth}{@{\extracolsep{\fill}}l c c c c c c}
\hline
\multirow{2}{*}{Model}
& \multicolumn{2}{c}{PC-MDE (O)}
& \multicolumn{2}{c}{SCS (O)}
& \multicolumn{2}{c}{PRA-CC} \\
\cline{2-7}
& $n$ & \shortstack{Mean $S_d$\\(95\% CI)}
& $n$ & \shortstack{Mean $S_d$\\(95\% CI)}
& $n$ & \shortstack{Mean $S_d$\\(95\% CI)} \\
\hline

GPT-5.6 Sol
& 100 & 0.624 [0.621, 0.628]
& 94  & \textbf{0.615} [0.611, 0.619]
& 40  & \textbf{0.599} [0.582, 0.616] \\

Claude Sonnet 5
& 88 & 0.606 [0.596, 0.615]
& 27 & 0.523 [0.467, 0.571]
& 53 & 0.492 [0.465, 0.519] \\

DeepSeek V4 Flash 0731
& 79 & \textbf{0.632} [0.627, 0.636]
& 48 & 0.582 [0.554, 0.604]
& 92 & 0.556 [0.535, 0.575] \\

Qwen3.5 397B A17B
& 100 & 0.631 [0.627, 0.635]
& 91  & 0.548 [0.533, 0.563]
& 75  & 0.492 [0.464, 0.519] \\

Qwen3.6 35B A3B
& 89 & 0.585 [0.570, 0.597]
& 78 & 0.522 [0.493, 0.548]
& 59 & 0.464 [0.431, 0.496] \\

Qwen3.8 27B
& 25 & 0.623 [0.616, 0.629]
& 23 & 0.613 [0.604, 0.620]
& 83 & 0.540 [0.515, 0.563] \\

Mistral Small 4 119B 2603
& 80 & 0.598 [0.588, 0.607]
& 64 & 0.414 [0.368, 0.456]
& 32 & 0.449 [0.403, 0.493] \\

GPT OSS 120B
& 92 & 0.603 [0.594, 0.611]
& 46 & 0.484 [0.438, 0.527]
& 50 & 0.498 [0.462, 0.532] \\

\hline
\end{tabular*}

\vspace{2pt}
\begin{minipage}{\textwidth}
\scriptsize

\end{minipage}
\end{table*}

Because optimization errors (OE) accounted for 65\% of failures on NP-hard tasks, we further assessed two complementary aspects of model performance: feasible-solution availability, measured by the number of effective answers, and optimization quality, measured by the mean distance-sensitive reference score ($S_d$). Table~\ref{tab:optimization_quality} reports both measures across the three NP-hard tasks, together with 95\% bootstrap confidence intervals (CIs) for $S_d$.

Effective-answer counts were generally high for PC-MDE (O), with seven models generating 79--100 effective answers, whereas Qwen3.8 27B produced only 25. Mean $S_d$ values ranged from 0.585 to 0.632. DeepSeek V4 Flash 0731 and Qwen3.5 397B A17B obtained the highest scores (0.632 and 0.631, respectively), with 79 and 100 effective answers. Despite generating only 25 effective answers, Qwen3.8 27B obtained a relatively high mean score of 0.623. In contrast, Qwen3.6 35B A3B generated 89 effective answers but recorded the lowest mean score (0.585).

Performance varied more substantially on SCS (O), for which mean $S_d$ ranged from 0.414 to 0.615. GPT-5.6 Sol and Qwen3.8 27B obtained nearly identical scores (0.615 and 0.613), although their effective-answer counts differed substantially (94 versus 23). A comparable contrast was observed between Qwen3.5 397B A17B and DeepSeek V4 Flash 0731. Qwen3.5 397B A17B generated 91 effective answers with a mean score of 0.548, whereas DeepSeek V4 Flash 0731 generated 48 effective answers but achieved a higher score of 0.582. Mistral Small 4 119B 2603 produced 64 effective answers but obtained the lowest mean score among the eight models (0.414).

In PRA-CC, GPT-5.6 Sol achieved the highest mean $S_d$ (0.599) with 40 effective answers, whereas DeepSeek V4 Flash 0731 generated the most effective answers (92) but achieved a lower score (0.556). Mistral Small 4 119B 2603 performed poorly on both measures, with 32 effective answers and a mean score of 0.449.

Across the three tasks, effective-answer counts and mean $S_d$ were not consistently aligned, indicating that feasible-solution generation and optimization quality capture distinct aspects of NP-hard problem-solving performance.

\subsection{Effect of Medical Semantic Framing on Model Performance}

\begin{figure}[!t]
\centerline{\includegraphics[width=\linewidth]{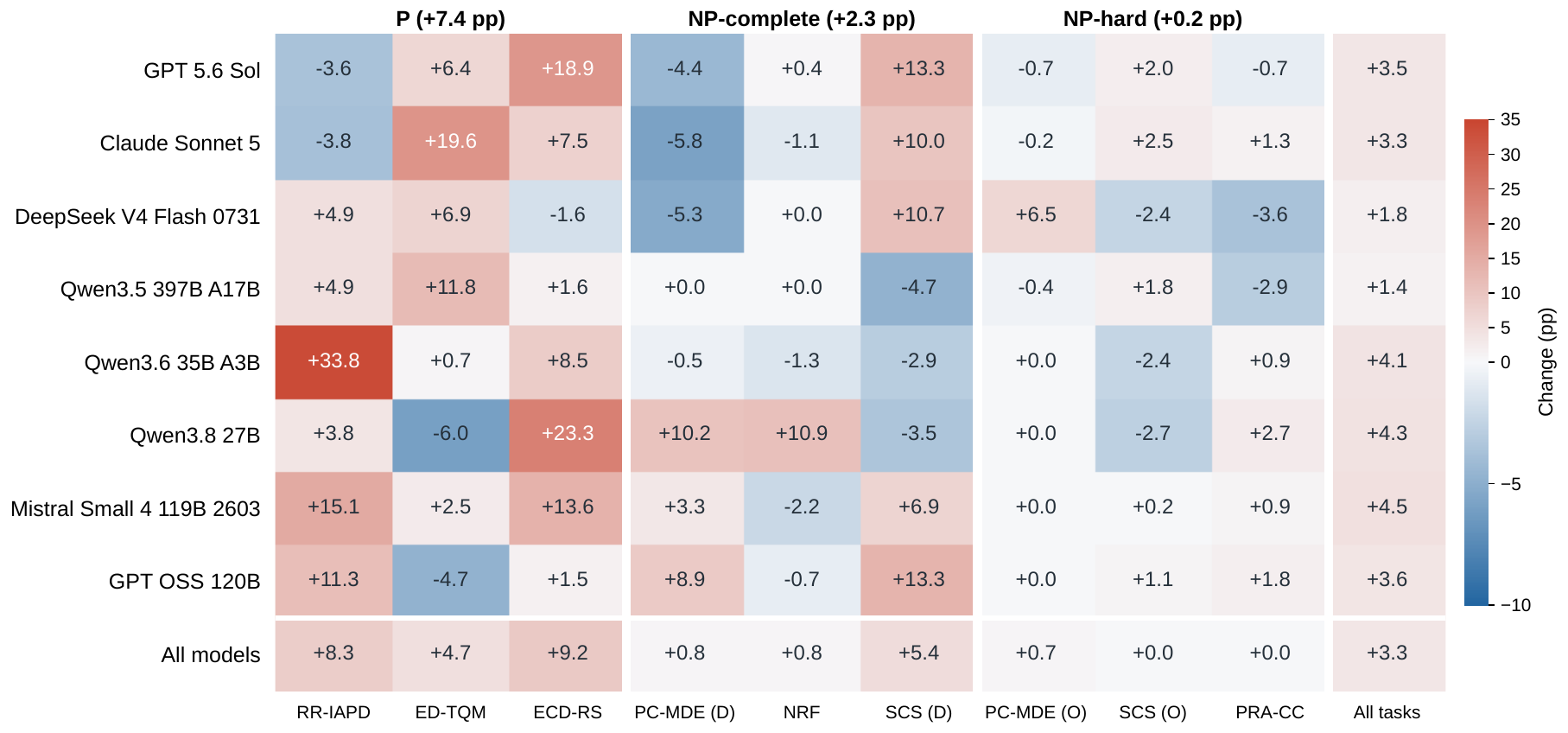}}
\caption{Changes in LLM performance from medical to symbolic representations}
\label{fig:medical_semantics_wa}
\end{figure}

We assessed the effect of medical semantic framing by comparing weighted accuracy (WA) between paired medical and non-medical instances representing the same underlying computational problems. As shown in Fig.~\ref{fig:medical_semantics_wa}, non-medical framing increased overall WA by 3.3 percentage points (pp), with improvements across all eight models ranging from 1.4 pp for Qwen3.5 397B A17B to 4.5 pp for Mistral Small 4 119B 2603. The effect varied across complexity classes, with gains of 7.4 pp for P tasks, 2.3 pp for NP-complete tasks, and only 0.2 pp for NP-hard tasks.

At the task level, the largest improvements occurred in ECD-RS (9.2 pp) and RR-IAPD (8.3 pp), followed by SCS (D) (5.4 pp) and ED-TQM (4.7 pp). In contrast, PC-MDE (D) and NRF showed smaller gains (both 0.8 pp), while differences were negligible in PC-MDE (O) (0.7 pp), SCS (O), and PRA-CC (both 0.0 pp). However, the effects varied substantially across individual model--task combinations. For example, Qwen3.6 35B A3B improved by 33.8 pp on RR-IAPD under non-medical framing, whereas Qwen3.8 27B performed 6.0 pp better on medically framed ED-TQM instances.

PC-MDE (O) showed a particularly heterogeneous pattern. Although its overall mean WA increased by only 0.7 pp under non-medical framing, this gain was primarily driven by DeepSeek V4 Flash 0731 (+6.5 pp). In contrast, GPT-5.6 Sol, Claude Sonnet 5, and Qwen3.5 397B A17B performed better under medical framing, with differences of -0.7, -0.2, and -0.4 pp, respectively. The remaining four models showed no difference between representations.

\begin{figure}[!t]
\centerline{\includegraphics[width=\linewidth]{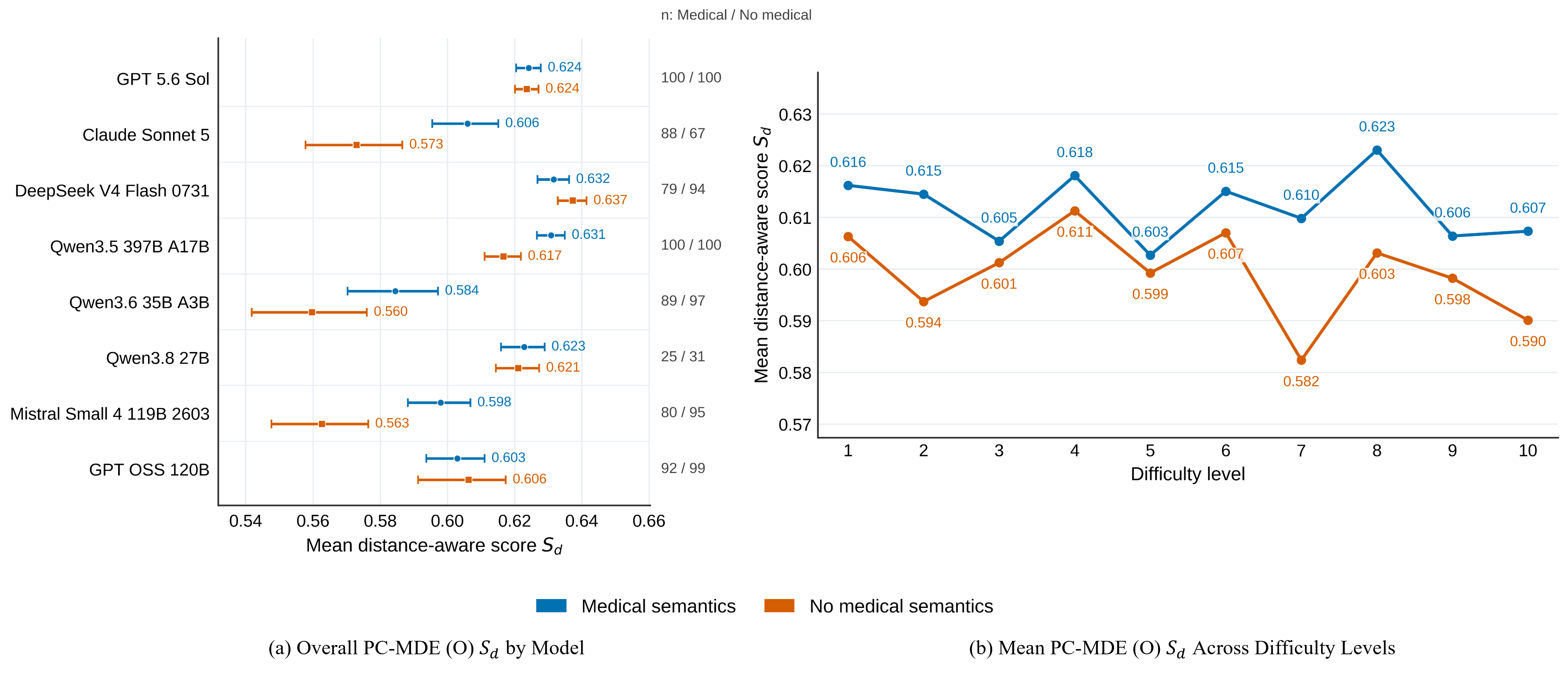}}
\caption{Effect of medical versus symbolic representations on optimization quality in PC-MDE (O).}
\label{fig:semantic_optimization_quality}
\end{figure}

Given the low WA observed for PC-MDE (O), we further compared effective-answer counts and mean distance-sensitive reference scores ($S_d$) to characterize solution availability and optimization quality (Fig.~\ref{fig:semantic_optimization_quality}).

Across the eight models, the total number of effective answers increased from 653 under medical framing to 683 under non-medical framing. DeepSeek V4 Flash 0731, Qwen3.6 35B A3B, Qwen3.8 27B, Mistral Small 4 119B 2603, and GPT OSS 120B generated more effective answers under non-medical framing. In contrast, Claude Sonnet 5 generated more effective answers under medical framing (88 versus 67), while GPT-5.6 Sol and Qwen3.5 397B A17B produced effective answers for all 100 instances under both conditions.

Among effective answers, five models achieved higher mean $S_d$ under medical framing. Mistral Small 4 119B 2603 scored 0.598 under medical framing and 0.563 under non-medical framing, whereas the corresponding values for Claude Sonnet 5 were 0.606 and 0.573. Qwen3.6 35B A3B (0.585 versus 0.560), Qwen3.5 397B A17B (0.631 versus 0.617), and Qwen3.8 27B (0.623 versus 0.621) also achieved higher scores under medical framing. Conversely, DeepSeek V4 Flash 0731 and GPT OSS 120B obtained slightly higher scores under non-medical framing (0.637 versus 0.632 and 0.606 versus 0.603, respectively). GPT-5.6 Sol achieved the same mean score (0.624) under both conditions.

When results were aggregated by instance-scale level, medical framing yielded a higher mean $S_d$ at all ten levels. The largest differences occurred at L7 (0.610 versus 0.582) and L8 (0.623 versus 0.603), and the advantage persistied at L10 (0.607 versus 0.590). Thus, removing medical semantics improved solution availability but did not consistently enhance correctness and generally resulted in lower optimization quality.

\section{Discussion}
\subsection{Discussion}

Clinical LLM benchmarks have predominantly assessed medical question answering, domain knowledge, and multi-step clinical reasoning \cite{singhal2025toward,lievin2024can,chen2025infusing}. However, clinical and hospital operational decisions also require applying predefined rules, satisfying interacting constraints, and optimizing competing objectives \cite{belien2025healthcareOR}. In these settings, answer correctness alone cannot establish whether decisions satisfy constraints or achieve satisfactory solution quality. We therefore developed a unified complexity-aware benchmark to characterize LLMs' computational decision-making capabilities and limitations by evaluating answer correctness, solution feasibility, failure patterns, and optimization quality across different computational requirements. Controlled instance scales and paired medical and symbolic representations further enable examination of the effects of problem size and clinical context.

Our benchmark extends the complexity-aware evaluation perspective adopted in NPHardEval \cite{fan2024nphardeval} from general algorithmic problems to clinically grounded decisions involving clinical rules, temporal requirements, staffing constraints, and resource allocation. We observed substantial performance differences across complexity classes, consistent with the general pattern reported in NPHardEval. Within our benchmark, the relationship between instance scale and accuracy also differed across task classes. Accuracy declined with increasing scale in P tasks, showed no consistent trend in NP-complete tasks, and depended on task structure in NP-hard tasks. In particular, surgical scheduling deteriorated at larger scales, whereas phenotype-based diagnosis optimization and patient-to-room allocation remained challenging even at smaller scales. Recent research on natural-language combinatorial optimization has likewise highlighted the influence of both instance size and problem structure on model performance \cite{jiang2026reasoning}. Because each complexity class is represented by distinct task families, the observed class-level differences cannot be attributed to computational complexity alone.

These performance differences were accompanied by distinct failure profiles. Token-limit errors (TE) accounted for approximately one-quarter of failures in both P and NP-complete tasks, whereas optimization errors (OE) accounted for 65\% of NP-hard failures, followed by TE (19\%) and hard-constraint violations (HV, 12\%). Task-specific analyses further showed how these failures manifested in individual decisions. In ECD-RS, incorrect NEWS2 scores did not always translate into incorrect risk categories; for example, Mistral Small 4 119B 2603 produced 362 cases with incorrect scores but correct risk classifications. By contrast, errors in RR-IAPD and ED-TQM directly affected pattern detection and patient prioritization. In NP-hard tasks, diagnostic errors involved phenotype misclassification and additional disease predictions, while scheduling and allocation errors included elective-case cancellations, specialty mismatches, room-preference violations, and capacity exceedances. Together, these findings show that task-specific analysis complements general failure categories by distinguishing errors in intermediate calculations and final decision outputs and identifying their manifestations in specific medical decisions.

The predominance of OE in NP-hard tasks further underscores the need to assess optimization quality beyond feasibility, as these errors represent feasible solutions with objective values worse than the reference values. A systematic review of LLM-based combinatorial optimization reported considerable variation in evaluation approaches, without a universally adopted performance metric \cite{daros2026llmco}. Recent benchmarks, including NLCO and ConstraintBench, have also assessed solution feasibility and objective quality as complementary dimensions \cite{jiang2026reasoning,tso2026constraintbench}. Consistent with this distinction, effective-answer counts and mean distance-sensitive reference scores ($S_d$) were not consistently aligned across models and tasks, indicating that generating more feasible solutions did not necessarily translate into higher optimization quality. By comparing feasible model-generated solutions against instance-specific sets of high-quality feasible references, $S_d$ provides a graded assessment of relative solution quality that complements effective-answer counts.

Input representation may also influence computational decision-making, as variations in clinical information presentation and natural-language formulations can affect diagnostic accuracy and constraint satisfaction \cite{hager2024evaluation,sharma2026schedbench}. Our paired design compares medical framing and symbolic representation while preserving the underlying instances, rules, constraints, and objectives. The accuracy advantage of symbolic representation decreased across complexity classes, from the largest in P tasks to marginal in NP-hard tasks. However, optimization quality showed a different pattern: in PC-MDE (O), mean $S_d$ was higher under medical framing for five of eight models and at all ten instance-scale levels, despite fewer effective answers. This may reflect the direct incorporation of phenotype-cluster coherence, disease coverage, and phenotype--disease associations into the PC-MDE (O) objective, suggesting that medical framing can provide task-relevant information for diagnostic optimization even when symbolic representation yields higher answer accuracy.

\subsection{Limitations and Future Work}

This study has several limitations. First, the benchmark uses synthetic but clinically grounded instances, which support controlled scaling and deterministic verification but cannot fully capture the uncertainty, incomplete information, and interdependencies of real clinical workflows. Second, each computational complexity class is represented by different task families, making it difficult to separate the effects of computational complexity from variations in task structure, constraints, and objectives. Third, the evaluation covered eight LLMs under specific inference configurations, limiting the generalizability of the findings to other models and inference strategies. Future work should extend evaluations to more realistic clinical and operational scenarios and broader model families, investigate the effects of prompting, decoding, and tool augmentation, and use shared feasible subsets to distinguish solution availability from conditional optimization quality. Further comparisons of semantic representations and standalone LLMs with hybrid LLM--solver systems could clarify the role of medical context and external optimization tools in improving decision quality.

\section{Conclusion}

This study developed a unified complexity-aware framework for evaluating LLMs in clinical and hospital operational decision-making. Our findings demonstrate that computational complexity, instance scale, and task-specific requirements jointly shape model performance. Task-specific analyses further connected computational failures to different stages of medical decision-making, revealing limitations that aggregate accuracy alone cannot capture. In NP-hard tasks, solution feasibility and optimization quality represented distinct aspects of problem-solving performance, highlighting the need to evaluate both the validity and quality of generated solutions. Representation effects also depended on the decision objective: symbolic representation generally favored answer accuracy, whereas medical framing could benefit optimization when clinical relationships were integral to the objective. Overall, this framework provides a multidimensional approach to characterizing LLM capabilities in structured medical decision-making and identifying decision processes requiring targeted verification.

\appendices 

\section{Prompt Template and Task Descriptions}
\label{app:prompt}
All benchmark tasks were formulated using the unified framework
$\mathcal{I}=(\mathcal{E},\mathcal{A},\mathcal{R},\mathcal{Q})$
and presented through a standardized prompt template. Each prompt contained seven components: clinical context, instance data, decision space, definitions and rules, validity constraints, task objective, and required output format.

\subsection{Shared Prompt Template}

    \begin{tcolorbox}[
        colback=gray!5,
        colframe=black!40,
        boxrule=0.5pt,
        arc=1pt,
        left=4pt,
        right=4pt,
        top=4pt,
        bottom=4pt
    ]
    \small
    \texttt{You are given the following clinical decision-making task: [TASK NAME].}
    
    \vspace{2pt}
    
    \texttt{Given [INPUT DATA], [TASK GOAL].}
    
    \vspace{2pt}
    
    \texttt{\# CLINICAL CONTEXT}\\
    \texttt{[Clinical background, assumptions, and limitations.]}
    
    \vspace{2pt}
    
    \texttt{\# INSTANCE DATA}\\
    \texttt{[Instance-specific data.]}
    
    \vspace{2pt}
    
    \texttt{\# DECISION SPACE}\\
    \texttt{[Allowed decisions or outputs.]}
    
    \vspace{2pt}
    
    \texttt{\# DEFINITIONS AND RULES}\\
    \texttt{[Formal definitions, thresholds, equations, and task-specific rules.]}
    
    \vspace{2pt}
    
    \texttt{\# VALIDITY CONSTRAINTS}\\
    \texttt{[Hard constraints and validity requirements.]}
    
    \vspace{2pt}
    
    \texttt{\# TASK OBJECTIVE}\\
    \texttt{[Task objective and success criteria.]}
    
    \vspace{2pt}
    
    \texttt{\# OUTPUT FORMAT STRICTLY REQUIRED}\\
    \texttt{[Exact output schema.]}
    \end{tcolorbox}
    
\subsection{RR-Interval Arrhythmia Pattern Detection (RR-IAPD)}

RR-IAPD detects four predefined temporal patterns in an ordered sequence of RR intervals. For each interval from the sixth onward, the baseline is the median of the five preceding intervals. An interval is classified as Short if its duration is below 80\% of the baseline, Long if above 120\%, and Normal otherwise. The four patterns are: (1) a Short interval immediately followed by a Long interval; (2) at least three consecutive Short--Long units separated by a constant number of intervening Normal intervals; (3) an RR interval lasting at least 2.0 s; and (4) a sliding window of 10 consecutive intervals containing at least eight adjacent pairs satisfying $|RR_{i+1}-RR_i|/RR_i \geq 3.25\%$. All occurrences are reported using their 1-based starting positions, including overlapping occurrences where applicable. For periodic patterns, only the starting position of each maximal qualifying chain is reported. The task detects predefined screening patterns rather than inferring underlying cardiac rhythm diagnoses.

\subsection{Emergency Department Triage Queue Management (ED-TQM)}

ED-TQM determines the processing order of patients awaiting evaluation by a single on-duty physician under dynamic Emergency Severity Index (ESI) priority escalation. Safe-wait thresholds are 10, 30, 60, and 120 min for ESI levels 2--5, respectively; ESI-1 patients are not escalated. Escalation occurs only when waiting time strictly exceeds the threshold for the current ESI level. After each upgrade, the corresponding threshold is subtracted from the waiting time, and the residual is evaluated against the threshold for the new ESI level, allowing cascading escalation of up to two levels per patient. At each service decision, the arrived patient with the highest effective priority is selected, with ties broken sequentially by vulnerability (age $<2$ or $\geq 65$ years), higher Numerical Rating Scale (NRS) pain scores, and earlier arrival time. Service is non-preemptive, and each patient must be served exactly once. The required output is the complete patient processing order.

\subsection{Early Clinical Deterioration Risk Stratification (ECD-RS)}

ECD-RS assesses clinical deterioration risk using the National Early Warning Score 2 (NEWS2) system \cite{rcp2017news2}. SpO$_2$ Scale 2 is used for patients with COPD or hypercapnic respiratory failure; otherwise, Scale 1 is applied consistently across all observations. For each of the seven physiological components, the maximum score across available observations is retained and summed to obtain the total NEWS2 score. Age is excluded.

\[
\mathrm{NEWS2}(p)
=
\sum_{j=1}^{7}
\max_{t\in\mathcal{T}_p}s_j(p,t),
\]
where $s_j(p,t)$ denotes the score of component $j$ at time $t$, and $\mathcal{T}_p$ is the set of available observation times.

Scores of 0--4 indicate Low Risk, unless any component scores 3 (Low-Medium Risk); scores of 5--6 indicate Medium Risk, and scores $\geq 7$ indicate High Risk. The highest applicable category takes precedence. Urgent clinical review is required if the total score is $\geq 5$ or any of five components (respiratory rate, SpO$_2$, temperature, systolic blood pressure, or heart rate) scores 3. Supplemental oxygen and consciousness do not independently trigger urgent review. The required outputs are the total NEWS2 score, risk category, and urgent-review status for each patient.

\subsection{Phenotype Clustering and Multi-Disease Explanation (PC-MDE)}

PC-MDE comprises a decision variant (PC-MDE (D)) and an optimization variant (PC-MDE (O)). Both tasks partition a patient's observed phenotypes into clinically coherent clusters, each assigned a non-empty set of candidate diseases. Each phenotype must belong to exactly one cluster, while diseases may be assigned to multiple clusters. Only candidate diseases and disease--phenotype associations provided in the instance may be used.

The explanation strength of disease $d$ for phenotype $p$ is defined by the conditional probability $P(p\mid d)$ when $p$ occurs in the disease profile, and zero otherwise. Pairwise phenotype similarities are provided in each instance. Cluster coherence is measured by the mean pairwise similarity among phenotypes within each cluster, with singleton clusters assigned zero coherence.

The total explanation score comprises five components: cluster coherence, normalized phenotype coverage (LocalFit), uncovered-phenotype penalty (Uncov), extra-phenotype penalty (Extra), and redundant disease-explanation penalty (Overlap). LocalFit measures the average maximum explanation strength across observed phenotypes, while Uncov penalizes the proportion of each phenotype left unexplained. Extra measures the proportion of an assigned disease's total phenotype-profile probability mass falling outside its corresponding cluster, including unobserved phenotypes. Overlap penalizes redundant explanations by summing the products of phenotype-specific explanation strengths across pairs of diseases assigned to the same cluster.

The five components are combined using fixed weights: 1 for cluster coherence, 1 for LocalFit, 0.05 for Uncov, 0.8 for Extra, and 0.01 for Overlap. Cluster coherence and LocalFit contribute positively to the total score, whereas the remaining components are penalties. PC-MDE (D) determines whether at least one valid partition and disease assignment achieves a predefined threshold $T$, returning \textsc{YES} or \textsc{NO}. PC-MDE (O) seeks the partition and disease assignments that maximize the same total explanation score.

\begin{table*}[t]
\centering
\caption{Entity and attribute mappings between medical and non-medical task representations.}
\label{tab:semantic_mapping}
\scriptsize
\renewcommand{\arraystretch}{1.0}
\setlength{\tabcolsep}{3pt}

\begin{tabularx}{\textwidth}{
    >{\raggedright\arraybackslash}p{1.65cm}
    >{\raggedright\arraybackslash}p{2.55cm}
    >{\raggedright\arraybackslash}p{2.6cm}
    >{\raggedright\arraybackslash}X
}
\toprule
\textbf{Medical Task} &
\textbf{Non-medical Task} &
\textbf{Entity Mapping} ($\boldsymbol{\mathcal{E}}$) &
\textbf{Attribute Mapping} ($\boldsymbol{\mathcal{A}}$) \\
\midrule

RR-IAPD &
Sequence Pattern Recognition &
RR intervals $\rightarrow$ numerical sequences &
Durations and order $\rightarrow$ values and positions \\

ED-TQM &
Dynamic Priority Scheduling &
Patients and physician $\rightarrow$ jobs and service resource &
Arrival, ESI, duration, age, NRS $\rightarrow$ arrival, priority, duration, job attributes \\

ECD-RS &
Rule-Based Scoring &
Patients $\rightarrow$ objects &
Physiological observations $\rightarrow$ timestamped numerical and categorical features \\

PC-MDE (D) &
Weighted Set-Cover Decision &
Diseases and phenotypes $\rightarrow$ candidates and features &
Disease--phenotype probabilities, phenotype similarities, threshold $\rightarrow$ candidate--feature weights, similarities, threshold \\

NRF &
Multi-Agent Shift Scheduling &
Nurses, shifts, days $\rightarrow$ agents, shifts, periods &
Qualifications, contracts, shift types, staffing demands $\rightarrow$ agent skills, contracts, shift categories, coverage \\

SCS (D) &
Resource Allocation Scheduling &
Surgeries and OR-days $\rightarrow$ jobs and resource slots &
Durations, urgency, specialties, OR capacities $\rightarrow$ job durations, priorities, types, resource capacities \\

PC-MDE (O) &
Probabilistic Set-Cover Optimization &
Diseases and phenotypes $\rightarrow$ candidates and features &
Disease--phenotype probabilities and phenotype similarities $\rightarrow$ candidate--feature weights and similarities \\

SCS (O) &
Resource Scheduling &
Surgeries and OR-days $\rightarrow$ jobs and resource slots &
Durations, urgency, specialties, OR capacities $\rightarrow$ job durations, priorities, types, resource capacities \\

PRA-CC &
Resource Assignment and Capacity Planning &
Patients and rooms $\rightarrow$ jobs and resources &
Demographics, stay intervals, room properties, specialty needs $\rightarrow$ job attributes, active intervals, resource policies, required types \\

\bottomrule
\end{tabularx}
\end{table*}

\subsection{Surgical Case Scheduling (SCS)}

SCS comprises a decision variant (SCS (D)) and an optimization variant (SCS (O)). Both tasks assign each surgery to at most one operating-room day (OR-day) or cancel it; surgeries cannot be split across multiple OR-days. The occupied time of each OR-day includes the durations of assigned surgeries and turnover times between consecutive surgeries (10 min for the same specialty and 20 min for different specialties), and must not exceed its capacity. The total penalty comprises urgency-weighted cancellation costs (20, 8, and 1 for emergency, urgent, and elective surgeries, respectively), a penalty of 3 for each surgery assigned to an OR-day that does not support its specialty, and an idle-time penalty of 0.01 per unused minute of OR-day capacity. SCS (D) determines whether at least one valid schedule satisfies a predefined total-penalty threshold, returning \textsc{YES} or \textsc{NO}. SCS (O) seeks a valid schedule that minimizes the same total penalty.

\subsection{Nurse Rostering Feasibility (NRF)}

NRF determines whether a valid nurse roster satisfies a predefined penalty threshold. Each nurse receives exactly one daily shift (Day, Evening, Night, or Off), and daily staffing requirements must be met. Soft-constraint penalties include 50 per day exceeding six consecutive working days; 100 per violation of the two-consecutive-Night limit; 300 per violation of senior-nurse coverage or junior-only Night restrictions; 100 per Night-to-Day transition; 50 per Night shift exceeding three per week; and 10 or 15 per weekly rest day below one or above two, respectively. Contract-specific workload limits over the full planning horizon are 10--12 shifts for full-time and 4--7 for part-time nurses, with penalties of 10 per shift below and 20 per shift above these ranges. Weeks comprise consecutive seven-day blocks, with incomplete final blocks evaluated over available days. The total penalty sums all soft-constraint violations. The output is \textsc{YES} if at least one valid roster satisfies the threshold, and \textsc{NO} otherwise.

\subsection{Patient-to-Room Assignment with Capacity Constraints (PRA-CC)}

PRA-CC assigns patients to hospital rooms throughout their stays while minimizing allocation penalties. Patient attributes include demographics, admission and discharge times, required medical specialisms, and room preferences; room attributes include capacity, gender policies, age restrictions, and supported specialisms. Hard constraints require uninterrupted room assignment throughout each stay without exceeding room capacity, while permitting transfers between consecutive assignment segments.

Penalties comprise 5 for gender-policy violations, 10 for age-policy violations, 5 for inadequate specialism support (priority $\geq 5$), and 11 per room transfer. Room-preference penalties are weighted by 0.8 and depend on room-capacity differences and assignment duration. The output is a longitudinal assignment schedule specifying the start day, end day, and room for each patient segment.

\section{Paired Medical and Symbolic Representations}
\label{app:semantic_mapping}

Table~\ref{tab:semantic_mapping} summarizes the correspondence between the medical and symbolic representations of the nine tasks. The symbolic counterparts replace medical entities, attributes, and terminology with non-medical analogues while preserving the underlying instance data, computational structures, constraints, decision rules, and objectives.

\FloatBarrier

\section{Reference-set Construction for NP-hard Optimization Tasks}
\label{app:reference_sampling}

Task-specific mixture samplers generated up to 16,384 feasible candidates per instance. Infeasible candidates were discarded, while duplicates were retained. Sampling used batches of up to 1,024 proposals, with an attempt limit of $\max(10,000,100N_{\mathrm{target}})$.

\textbf{PC-MDE (O).}
The sampler comprised ten equally weighted components: five baseline-guided ($\epsilon\in\{0.02,0.10,0.30,0.65,1.00\}$), four phenotype-association-guided ($\lambda\in\{4,8,12,20\}$; disease-selection $\epsilon=0.35$), and one uniform. Clusters were constructed sequentially, with empty disease subsets resampled. Uniform sampling used completion counts to generate valid partitions.

\textbf{SCS (O).}
The sampler comprised twelve equally weighted components: six baseline-guided with
$(\epsilon,c)\in\{(0.02,0.20),\allowbreak
(0.08,0.20),\allowbreak
(0.25,0.20),\allowbreak
(0.60,0.20),\allowbreak
(1.00,0.03),\allowbreak
(1.00,0.20)\}$,
and six objective-increment-guided with
$\beta\in\{0,0.1,0.3,0.6,1,2\}$.
Surgeries were ordered by cancellation penalty per unit duration, retaining original order for ties. Objective increments accounted for specialty mismatch, idle time, and turnover. Capacity was checked during or after schedule construction according to turnover conditions.

\textbf{PRA-CC.}
Five equally weighted baseline-guided components used $\epsilon\in\{0.02,0.10,0.30,0.65,1.00\}$. Room selection excluded assignments exceeding remaining capacity. Patients were processed by day and ID, with consecutive assignments to the same room merged.

\textbf{Candidate validation.}
Objective values were rounded to ten decimal places and ranked in ascending order, with the PC-MDE (O) score negated for ranking. The first three valid candidates in the first nonempty batch were independently rescored using the original objectives (relative and absolute tolerances: $10^{-10}$ and $10^{-7}$). Duplicates were retained without importance reweighting and contributed equally to $S_d$.

Detailed sampling algorithms, parameter configurations, and validation procedures are provided in the publicly available code repository: \url{https://github.com/PAI-CUHK/clinical-decision-complexity-benchmark}.

\section*{References}

\bibliographystyle{IEEEtran}
\bibliography{ref}

\end{document}